\documentclass[10pt,letterpaper,twocolumn]{article}
\usepackage[letterpaper,margin=0.85in,columnsep=0.25in]{geometry}
\usepackage[T1]{fontenc}
\usepackage{mathptmx}
\usepackage{amsmath,amssymb,booktabs,array,tabularx,graphicx,enumitem}
\usepackage{microtype,cite,url,float}
\floatstyle{ruled}\newfloat{algorithm}{t}{loa}\floatname{algorithm}{Algorithm}
\usepackage[font=small,labelfont=bf]{caption}
\usepackage[hidelinks]{hyperref}
\hypersetup{pdftitle={Revisiting spherical SIFT},pdfauthor={Kei Ishikawa}}
\title{Revisiting spherical SIFT}
\author{Kei Ishikawa\\\normalsize Independent researcher}
\date{}
\begin{document}
\maketitle
\begin{abstract}
Matching points between $360^\circ$ panoramas is the first step of 3D reconstruction from them.
The convenient way is to run ordinary SIFT on the panorama, but near its top and bottom, where the image is stretched, almost all matches are lost once the camera tilts.
Conventional spherical adaptations of SIFT are designed to avoid this, though we find experimentally that an established one still loses most of these matches.
To address this gap, we conduct an ablation study and pinpoint the three steps that cause the loss: where the image is sampled, against which directions gradients are measured, and how the orientation of a keypoint is chosen.
We then modify these steps following one geometric principle: describe each keypoint in its local tangent frame instead of global panorama coordinates.
Our experiments demonstrate that spherical SIFT with the three modifications matches keypoints near the top and bottom of panoramic images almost as reliably as in the rest of the image, even when the camera is tilted.
Thus, our work identifies three modifications that make the idea of spherical SIFT work across the whole panorama.
\end{abstract}
\section{Introduction}

Panoramic images are now part of everyday work in 3D vision.
Affordable $360^\circ$ cameras record a whole scene in one shot~\cite{dasilveira2022}, and more than a million $360^\circ$ videos have been collected from YouTube alone~\cite{wallingford2024}.
Robots navigate with panoramas, and people use them for virtual tours, for inspection and to document buildings.
Many of these uses need a 3D reconstruction, which starts by matching points between images.
COLMAP, a widely used reconstruction program, has recently begun to read panoramas directly~\cite{colmap410}.

\begin{figure}[t]
\centering
\includegraphics[width=\columnwidth]{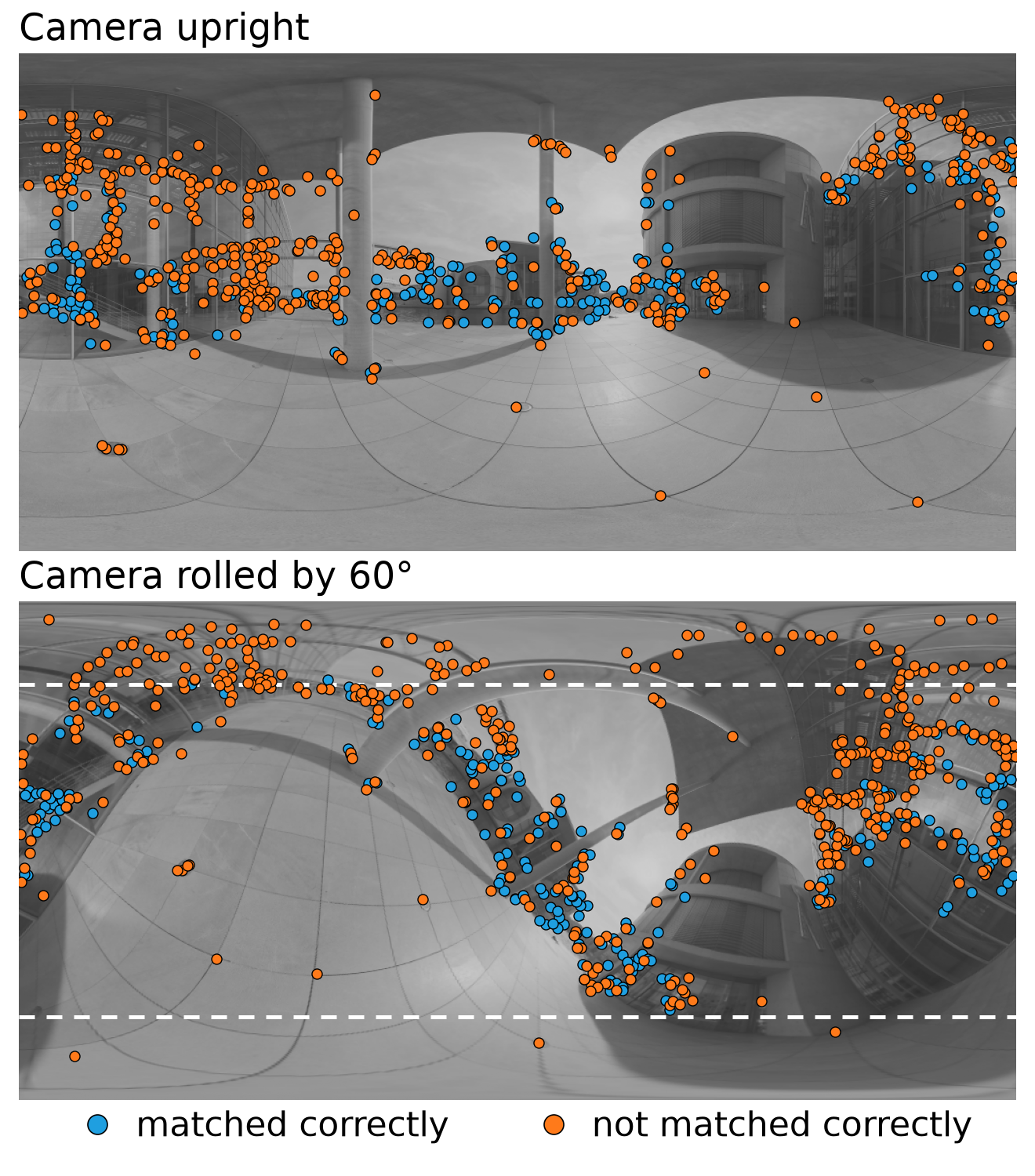}
\caption{An illustrative example of how naively applying SIFT to panoramic images costs matches near the top and bottom.
COLMAP's SIFT runs directly on an upright panorama and on a copy with the camera rolled by $60^\circ$.
Each dot is a keypoint of the upright panorama, drawn at its true position in both.
Within $30^\circ$ of a pole of the sphere (beyond the dashed lines), 1 of 108 keypoints is matched correctly.
Within $30^\circ$ of the equator of the sphere, 150 of 312 are.}
\label{fig:cost}
\end{figure}

The convenient way to match panoramas is to run ordinary SIFT~\cite{lowe2004} on them, as if they were flat photographs.
SphereSfM~\cite{jiang2024sfm} does so, and so does COLMAP by default.
This is a sensible and convenient choice.
SIFT is reliable and available everywhere, and while the camera is held upright, objects at the side of the camera look much the same from one panorama to the next.
But the choice has a cost.
When the camera tilts, objects move towards the top and the bottom of the panorama, where the image is stretched.
Figure~\ref{fig:cost} shows what happens then.
We rolled the camera in 20 panoramas by $30^\circ$, $60^\circ$ and $90^\circ$.
Of all the keypoints that landed within $15^\circ$ of a pole of the sphere, only 0.3\% were matched correctly with COLMAP's SIFT.

This stretching near the top and bottom has been a well-known problem for panoramic images.
To avoid it, Taira et al.~\cite{taira2015} rotate the panorama several times and keep only keypoints near the middle of each copy, where the image is hardly stretched.
COLMAP's documentation recommends cutting the panorama into flat perspective views~\cite{colmaprigs}.
Both let standard tools do their work and recover many matches.
A more direct idea is to adapt the SIFT algorithm to the spherical geometry of panoramic images, so that nothing is stretched.
We call this idea \emph{spherical SIFT}, and it is our main focus in this paper.
Earlier works by Hansen et al.~\cite{hansen2007} and Cruz-Mota et al.~\cite{cruzmota2012} developed this idea into complete methods.
As nothing is stretched on the sphere, one would expect spherical SIFT to match keypoints near the poles as reliably as elsewhere.
In our experiments, however, the method of Cruz-Mota et al.\ still loses most matches near the poles of the sphere.
Taira et al.\ also found its benefit to be limited: it is more precise than ordinary SIFT at most rotation angles, but less precise once the camera moves.
What causes this gap between expectation and performance?
Earlier works did not fully identify the mechanism behind this gap.
Some prior analyses of individual parts partially address it~\cite{arican2010report,jiang2023}, but to our knowledge none of them fully explains it.

This paper answers the above question.
To describe a keypoint, the spherical SIFT by Cruz-Mota et al.\ chooses its orientation, samples the image around it, and measures the directions of the gradients there.
In an ablation study, we replace these three steps with our proposed versions one after another, on the same keypoints.
With all three steps replaced, 96\% of the keypoints that land within $15^\circ$ of a pole are matched correctly when the camera rolls, instead of 36\% with the original method.
At the same SIFT scales, spherical SIFT with these three modifications matches about as well as ordinary SIFT near the equator and significantly better near the poles.

\section{Background}

\subsection{Geometry of panoramic images}

A $360^\circ$ panorama is an image $I:\mathbb{S}^2\to\mathbb{R}$ on the unit sphere of viewing directions.
It is stored in the \emph{equirectangular} projection as an array of $2H\times H$ pixels with integer indices $(x,y)$, where $0\le x<2H$ and $0\le y<H$.
The centre of pixel $(x,y)$ has the longitude $\lambda\in(-\pi,\pi)$ and the latitude $\varphi\in(-\pi/2,\pi/2)$ given by
\begin{equation}
\lambda=\bigl(x+\tfrac12\bigr)\delta-\pi,\qquad \varphi=\bigl(y+\tfrac12\bigr)\delta-\frac{\pi}{2},\qquad \delta=\frac{\pi}{H}.
\label{eq:pixel}
\end{equation}
In camera axes that point right, down and forward, its viewing direction is
\begin{equation}
q(\lambda,\varphi)=(\cos\varphi\sin\lambda,\ \sin\varphi,\ \cos\varphi\cos\lambda)^\top.
\label{eq:ray}
\end{equation}
We call $\varphi=0$ the \emph{equator} and $\varphi=\pm\pi/2$ the \emph{poles}.
Away from the poles, the unit vectors towards east and south,
\begin{equation}
e(q)=\frac{1}{\cos\varphi}\frac{\partial q}{\partial\lambda},\qquad s(q)=\frac{\partial q}{\partial\varphi},
\label{eq:axes}
\end{equation}
form an orthonormal basis of the tangent plane $T_q\mathbb{S}^2=\{v\in\mathbb{R}^3: q\cdot v=0\}$.
By \eqref{eq:axes}, a step $d\lambda$ covers an angle of $\cos\varphi\,d\lambda$ on the sphere, while a step $d\varphi$ covers $d\varphi$.
The panorama therefore stretches the neighbourhood of $q$ horizontally by the factor $1/\cos\varphi$, which is $1$ at the equator, $2$ at $60^\circ$ latitude and unbounded towards the poles.

A rotation of the camera acts on the sphere as a matrix $R\in SO(3)$, and the rotated image $I'$ satisfies
\begin{equation}
I'(Rq)=I(q)\quad\text{for all } q\in\mathbb{S}^2.
\label{eq:rotation}
\end{equation}
The map $q\mapsto Rq$ preserves all angles and distances on the sphere, but it can change the latitude $\varphi$ and with it the stretching in the panorama.
A \emph{roll}, a rotation about the forward axis, can carry points from the equator towards the poles, where the stretching is strongest (Fig.~\ref{fig:cost}, bottom).

\subsection{SIFT and its perspective-image assumption}\label{sec:sift}

SIFT~\cite{lowe2004} is defined for an image $J:\mathbb{R}^2\to\mathbb{R}$.
Let $L(\cdot,\sigma)=G_\sigma*J$ be the image blurred by a Gaussian of standard deviation $\sigma$.
A \emph{keypoint} $(u,\sigma)$ is a local extremum of $D(u,\sigma)=L(u,k\sigma)-L(u,\sigma)$ over position and scale, for a constant $k>1$.
Let $\alpha(z)$ be the direction of the gradient $\nabla L(z,\sigma)$ at a point $z$.
The \emph{orientation} $\theta$ of the keypoint is a peak of the histogram
\begin{equation}
h(\vartheta)=\sum_{z} \rho(\|z-u\|)\,\|\nabla L(z,\sigma)\|\,\mathbf{1}[\alpha(z)\in B_\vartheta],
\label{eq:hist}
\end{equation}
where $\rho$ is a Gaussian weight and $B_\vartheta$ is the bin of the direction $\vartheta$.
The \emph{descriptor} reads the gradients on a square grid with spacing $\kappa\sigma$ for a constant $\kappa>0$, rotated by the matrix $R_\theta$ to the orientation,
\begin{equation}
z_{ij}=u+\kappa\sigma\,R_\theta\,(i,j)^\top,
\label{eq:grid}
\end{equation}
and collects the relative directions $\alpha(z_{ij})-\theta$, weighted by $\|\nabla L(z_{ij},\sigma)\|$ and a Gaussian of the distance to $u$, in histograms over $4\times4$ cells of the grid.
If $J$ is rotated in the image plane, then $\theta$ and the grid rotate with it, and the descriptor stays the same up to the effects of sampling and histogram bins.

Equations \eqref{eq:hist} and \eqref{eq:grid} are designed for a \emph{perspective image}, which comes from the standard pinhole camera model.
They measure all offsets $z-u$ in one unit of length and all directions $\alpha(z)$ against the same two axes.
On the sphere, the pixel coordinates of a panorama provide neither: the angle covered by a horizontal offset depends on $\varphi$, and the axes $e(q)$ and $s(q)$ depend on $q$.

\subsection{The idea of spherical SIFT}

\begin{figure}[t]
\centering
\includegraphics[width=\columnwidth]{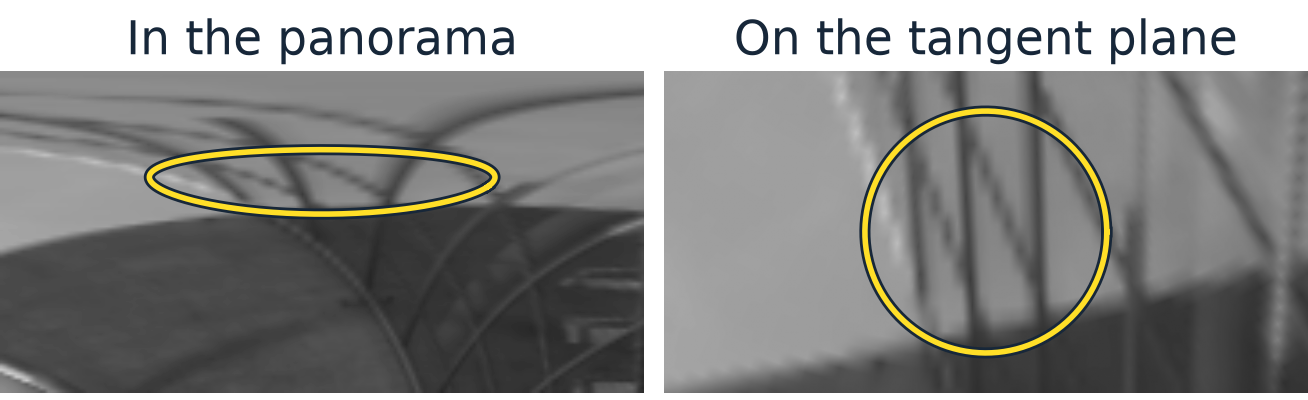}
\caption{An example of a keypoint near a pole.
The yellow line encloses the same part of the scene in both images.
In the panorama it is stretched horizontally.
Once it is projected onto the perspective image $J_p$, the stretching disappears.}
\label{fig:patch}
\end{figure}

Spherical SIFT carries out these steps on $\mathbb{S}^2$ instead of in the image plane.
Let $p\in\mathbb{S}^2$ be a keypoint.\footnote{Keypoints on the sphere are the local extrema of $D$ over position and scale, as in Section~\ref{sec:sift}, with the blur computed on the sphere.
The pixel grid only provides starting points, from which we climb to the peak.
In Fig.~\ref{fig:main} and Table~\ref{tab:move}, ordinary SIFT and our method both use this search (Appendix~\ref{app:recipe}).}
A virtual pinhole camera at the centre of the sphere, with unit focal length and its optical axis along $p$, has as its image plane the plane tangent to the sphere at $p$.
It records the perspective image
\begin{equation}
J_p(v)=I\!\left(\frac{p+v}{\|p+v\|}\right),\qquad v\in T_p\mathbb{S}^2,
\label{eq:patch}
\end{equation}
which is free of stretching at its centre $v=0$, wherever $p$ lies (Fig.~\ref{fig:patch}).
If the camera rotates, \eqref{eq:rotation} gives
\begin{equation}
J'_{Rp}(Rv)=J_p(v).
\label{eq:patchrotation}
\end{equation}
The perspective image at the keypoint therefore stays the same, up to a rotation of its axes.
The orientation has to determine this rotation from the image itself.
Mauthner et al.~\cite{mauthner2006} described features in such perspective images, Hansen et al.~\cite{hansen2007iros} in local images whose radius is the angle on the sphere, and Cruz-Mota et al.\ worked directly on the sphere.

\subsection{The method of Cruz-Mota et al.}

Cruz-Mota et al.~\cite{cruzmota2012} define all steps of SIFT on the sphere.
The blurred image $L(\cdot,\sigma)$ is obtained from the heat equation on $\mathbb{S}^2$, so the blur covers the same angle at every latitude.
We measure $\sigma$ in pixels at the equator, which corresponds to the angle $\sigma\delta$.
Away from the poles, the gradient of $L$ at $q$ is the tangent vector
\begin{equation}
\nabla L(q)=\frac{1}{\cos\varphi}\frac{\partial L}{\partial\lambda}\,e(q)+\frac{\partial L}{\partial\varphi}\,s(q)\in T_q\mathbb{S}^2.
\label{eq:gradient}
\end{equation}
For a keypoint $p=q(\lambda_p,\varphi_p)$, the method makes three choices, which we investigate in the next section.
\begin{description}[leftmargin=1em,itemsep=1pt,topsep=3pt]
\item[Directions.] The direction of a gradient is the angle from south towards east at its own sample,
\begin{equation}
\alpha(q)=\operatorname{atan2}\bigl(\nabla L(q)\cdot e(q),\ \nabla L(q)\cdot s(q)\bigr).
\label{eq:cmdirections}
\end{equation}
\item[Orientation.] The orientation $\theta$ is a peak of the histogram \eqref{eq:hist} of the directions $\alpha(q)$ over the pixels $q$ in a window around $p$, weighted by a Gaussian of the angle between $p$ and $q$. A keypoint can have several orientations.
\item[Samples.] The descriptor collects the relative directions $\alpha(q_{ij})-\theta$ at pixels of the panorama that are rotated about $p$ by the orientation,
\begin{equation}
q_{ij}=\operatorname{Rot}_p(\theta)\,q(\lambda_p+i\delta,\ \varphi_p+j\delta),
\label{eq:cmsamples}
\end{equation}
where the half-integers $i$ and $j$ count columns and rows from the keypoint, $\operatorname{Rot}_p(\theta)$ rotates from south towards east at $p$, and each $q_{ij}$ is rounded to the nearest pixel.
\end{description}
All three choices refer to the pixel grid of the panorama or to its axes $e(q)$ and $s(q)$.

\section{Proposed Modifications}

\subsection{Geometric principle}

\begin{figure}[t]
\centering
\includegraphics[width=\columnwidth]{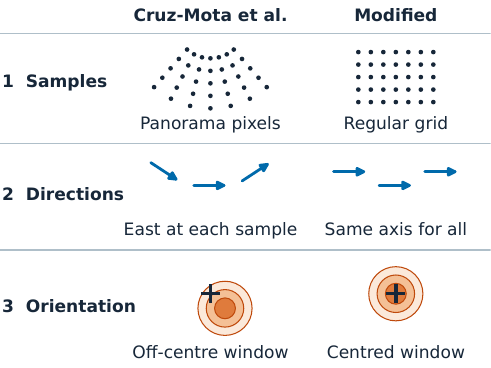}
\caption{The three modifications near a pole (schematic).
Dots are samples around the keypoint, seen from above.
Arrows are the axes against which gradients are measured.
Rings show the weight of the window that decides the orientation, and the cross is the keypoint.
The centred window corrects an offset in the reference implementation by Cruz-Mota et al., which is not part of their original paper.}
\label{fig:repairs}
\end{figure}

A descriptor $d(I,p,\sigma)$ is invariant to camera rotation if
\begin{equation}
d(I',Rp,\sigma)=d(I,p,\sigma)\quad\text{for all } R\in SO(3),
\label{eq:invariance}
\end{equation}
with $I'$ from \eqref{eq:rotation}.
By \eqref{eq:patchrotation}, this holds for every descriptor that is computed from $J_p$ in axes that rotate with the image.
The axes of the panorama do not: in general, $e(Rq)\ne R\,e(q)$ and $s(Rq)\ne R\,s(q)$.
The samples \eqref{eq:cmsamples} therefore do not rotate with the image, and the relative directions from \eqref{eq:cmdirections} change with $R$.
To address this gap, we introduce three modifications that follow one geometric principle:
\begin{quote}
\emph{Describe each keypoint in its local tangent frame instead of global panorama coordinates.}
\end{quote}
The local tangent frame is an orthonormal basis $(b,b_\perp)$ of $T_p\mathbb{S}^2$, where the unit vector $b$ is the orientation of the keypoint and $b_\perp=p\times b$.
Figure~\ref{fig:repairs} shows the modifications, and Algorithm~\ref{alg:method} summarizes the whole method.

\subsection{First modification: the samples}

Before rounding, neighbouring samples in \eqref{eq:cmsamples} are $\delta$ apart along a column, but only about $\delta\cos\varphi$ apart along a row.
Near a pole, $\cos\varphi$ changes strongly within the window.
The spacing within a row therefore shrinks towards the pole, and the samples do not form a square.
Their pattern depends on $\varphi_p$, which changes when the camera rotates.
We instead lay a regular square grid in the tangent plane and map it to the sphere,
\begin{equation}
q_{ij}=\exp_p\bigl(\kappa\sigma\delta\,(i\,b+j\,b_\perp)\bigr),
\label{eq:samples}
\end{equation}
where the grid is centred on $p$ and has the spacing $\kappa\sigma\delta$ (values in Appendix~\ref{app:recipe}).
The exponential map $\exp_p(v)=\cos(\|v\|)\,p+\sin(\|v\|)\,v/\|v\|$ moves from $p$ along the great circle in the direction $v$ by the angle $\|v\|$, with $\exp_p(0)=p$.

\subsection{Second modification: the directions}

The axes $e(q)$ and $s(q)$ in \eqref{eq:cmdirections} differ between samples.
Consider two samples at the same latitude $\varphi$ whose longitudes differ by $\Delta\lambda\in[0,\pi)$.
Measured from the great circle that joins them, the directions of their east vectors differ by the angle $\eta$ with
\begin{equation}
\tan\frac{\eta}{2}=|\sin\varphi|\,\tan\frac{\Delta\lambda}{2}.
\label{eq:convergence}
\end{equation}
At the equator $\eta=0$, but near a pole $\eta$ approaches $\Delta\lambda$, which can be large even between nearby samples.
Gradients that are parallel in $J_p$ can then receive different directions.
We bring each gradient $g\in T_q\mathbb{S}^2$ to the keypoint by \emph{parallel transport} along the shortest great-circle arc from $q$ to $p$,
\begin{equation}
\mathcal{T}_{q\to p}\,g=g-\frac{g\cdot p}{1+p\cdot q}\,(p+q),
\label{eq:transport}
\end{equation}
which preserves its length and its angle to the arc (Appendix~\ref{app:geometry}).
With $g_{ij}=\mathcal{T}_{q_{ij}\to p}\nabla L(q_{ij})$, the descriptor collects the directions
\begin{equation}
\beta_{ij}=\operatorname{atan2}(g_{ij}\cdot b_\perp,\ g_{ij}\cdot b),
\label{eq:directions}
\end{equation}
so that all of them are measured against the same two axes.
As in SIFT, each is weighted by $\|g_{ij}\|$ and by a Gaussian of the distance to $p$, so a zero gradient does not contribute.

\subsection{Third modification: the orientation}

The local tangent frame rotates with the image only if the orientation does, that is, if $b'=Rb$.
The paper of Cruz-Mota et al.\ describes a window centred on the keypoint.
In their program the weight is centred one row below and one column to the right of the keypoint.
This offset is fixed in the panorama and does not rotate with the image, so the keypoint may get another orientation when the camera rolls.
We centre the window and take the direction of the weighted sum of the transported gradients,
\begin{equation}
b=\frac{m}{\|m\|},\qquad m=\sum_{q\in W_p} \rho\bigl(\angle(p,q)\bigr)\,\mathcal{T}_{q\to p}\nabla L(q),
\label{eq:orientation}
\end{equation}
where $W_p$ is a set of samples around $p$ and $\rho(r)=\exp\bigl(-r^2/(2\,(1.5\,\sigma\delta)^2)\bigr)$.
A histogram with a centred window and four further changes scores within half a percentage point of the sum (Appendix~\ref{app:steps}).
We prefer the sum because it gives one orientation, and so one descriptor, per keypoint.
More keypoints then fit into the same storage.

\begin{algorithm}[t]
\caption{Spherical SIFT with the three modifications}
\label{alg:method}
\small
\textbf{Input:} panorama $I$. \textbf{Output:} keypoints and descriptors.
\begin{enumerate}[leftmargin=1.6em,itemsep=0pt,topsep=2pt]
\item Compute the blurred images $L(\cdot,\sigma)$ on the sphere.
\item Find the local extrema $(p,\sigma)$ of $D$ (Appendix~\ref{app:recipe}). For each of them:
\item \textbf{Modification 3.} Compute the orientation $b$ by \eqref{eq:orientation} and set $b_\perp=p\times b$.
\item \textbf{Modification 1.} Lay out the samples $q_{ij}$ by \eqref{eq:samples}.
\item \textbf{Modification 2.} Transport the gradients to $p$ by \eqref{eq:transport} and compute their directions $\beta_{ij}$ by \eqref{eq:directions}.
\item Collect the directions in $4\times4$ cells of 8 bins, as SIFT does, and normalize.
\end{enumerate}
\end{algorithm}

\subsection{Invariance to camera rotation}

\textbf{Proposition 1.} Let $I'(Rq)=I(q)$ for a rotation $R$, let $W_{Rp}=R\,W_p$, let $m\ne0$, and let no sample lie opposite to $p$, at $-p$.
Then $b'=Rb$, and the descriptor computed by \eqref{eq:samples}, \eqref{eq:directions} and \eqref{eq:orientation} satisfies \eqref{eq:invariance} for this $R$.

\emph{Proof.} The blur on the sphere commutes with rotations, so $L'(Rq)=L(q)$ and $\nabla L'(Rq)=R\,\nabla L(q)$.
Rotations are linear and preserve dot products, so \eqref{eq:transport} gives $\mathcal{T}_{Rq\to Rp}\,R=R\,\mathcal{T}_{q\to p}$.
Therefore $m'=Rm$, and with it $b'=Rb$ and $b'_\perp=Rp\times Rb=Rb_\perp$.
By \eqref{eq:samples}, $q'_{ij}=Rq_{ij}$, and hence $g'_{ij}=Rg_{ij}$.
The dot products in \eqref{eq:directions} and the lengths $\|g_{ij}\|$ are then unchanged, and so is the descriptor.~$\square$

Our program meets the condition $W_{Rp}=R\,W_p$ only approximately, because its samples $W_p$ lie on a dense grid aligned with $e(p)$ and $s(p)$.
Pixel sampling, interpolation and the localization of keypoints introduce further small errors, to which the orientation is most sensitive where $\|m\|$ is small.
Appendix~\ref{app:geometry} gives the full derivation.
It also compares \eqref{eq:samples} with the perspective image \eqref{eq:patch}: for $\sigma=2$ pixels and a $1024\times512$ panorama, corresponding samples lie at most $0.04^\circ$ apart.

\section{Experiments}\label{sec:experiments}

\subsection{Experimental setup}\label{sec:setup}

To quantify how the match quality changes with camera rotation, we take 20 public panoramas of $1024\times512$ pixels and roll each of them by $30^\circ$, $60^\circ$ and $90^\circ$.
This yields a synthetic dataset with known ground-truth correspondences.
Figure~\ref{fig:main} shows the matching accuracy at each latitude under random camera rotations, on 15 further panoramas.
Additionally, to evaluate camera translation, we render each of these 15 panoramas as the walls of a simulated room and move the camera inside it, following Taira et al.~\cite{taira2015}.
A match is correct if it lies within $0.5^\circ$ of its ground-truth position.
The matching score is the share of the keypoints of the first image that are matched correctly.

We conduct two types of comparison.
Table~\ref{tab:steps} isolates the effect of each modification, and every version describes the same keypoints in both images.
Figure~\ref{fig:main} and Table~\ref{tab:move} compare our method with all three modifications against the baseline methods, and every method detects its own keypoints.
The two comparisons use different panoramas and rotations.
In addition, Table~\ref{tab:steps} uses keypoints of a single scale, whereas Figure~\ref{fig:main} and Table~\ref{tab:move} use keypoints of all scales, which are harder to match after a rotation.
Their matching scores are therefore not directly comparable (details in Appendix~\ref{app:tests}).
With its default settings, the program of Cruz-Mota et al.\ detects few keypoints in images of this size.
For a fair comparison, we therefore double the image size and lower its contrast threshold to a quarter, which increases its number of correct matches.
In Appendix~\ref{app:tests}, we discuss the details.
We publicly release our reference implementation and the code of our experiments.\footnote{\url{https://github.com/kstoneriv3/spherical-sift}}

\subsection{Ablation study}

\begin{table}[t]
\centering
\caption{Ablation study under camera roll: matching score (\%) as the modifications are added one after another.
The matching score is the percentage of keypoints in the first image that are matched to within $0.5^\circ$ of their true position in the second image.
All versions describe the same keypoints.
``Near a pole'' means that the keypoint lands within $15^\circ$ of a pole.}
\label{tab:steps}
\begin{tabular*}{\columnwidth}{@{\extracolsep{\fill}}lcc@{}}
\toprule
& Near a pole & Elsewhere\\
\midrule
Cruz-Mota et al. & 36 & 87\\
+ our samples & 65 & 88\\
+ our directions & 84 & 89\\
+ our orientation (ours) & \textbf{96} & \textbf{94}\\
\bottomrule
\end{tabular*}
\end{table}

We start from the descriptor of Cruz-Mota et al.\ and replace its three steps with ours, one after another.
Near a pole, every modification increases the matching score, and the samples contribute most (Table~\ref{tab:steps}).
Together, the three modifications raise the score from 36\% to 96\%.
Elsewhere, the method of Cruz-Mota et al.\ already reaches 87\%, and most of the remaining gain comes from the orientation.
The gain of each modification depends on the order in which they are added (Appendix~\ref{app:steps}).
The three steps therefore account for most of the matches lost near the poles.

\subsection{Comparison under camera rotation}

\begin{figure}[t]
\centering
\includegraphics[width=\columnwidth]{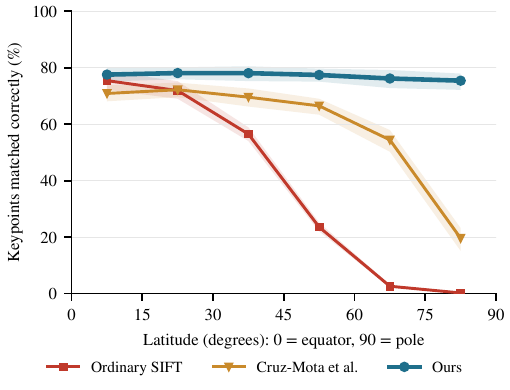}
\caption{Matching score under random camera rotations, from the equator (left) to the poles (right).
Every method detects its own keypoints and stores at most 800 descriptors per image.
Ordinary SIFT and ours search the same scales in the same way and both take the orientation from our weighted sum.
The latitude of a keypoint is that of its position before or after the rotation, whichever lies closer to a pole.
Each of the 15 panoramas is rotated by six random rotations, which are drawn separately for each panorama and shared by all methods (Appendix~\ref{app:tests}).
Shaded bands stand for 95\% confidence intervals, obtained by bootstrapping over the panoramas.}
\label{fig:main}
\end{figure}

Figure~\ref{fig:main} compares our method with ordinary SIFT and the method of Cruz-Mota et al.
Near the equator, the three methods perform similarly, and each matches at least 70\% of its keypoints.
Towards the poles, the score of ordinary SIFT drops to almost zero and that of the method of Cruz-Mota et al.\ to 20\%.
In contrast, our method still matches 75\% of the keypoints within $15^\circ$ of a pole.
SIFT on six rotated copies of the panorama also reduces the stretching and matches 63\% there (Appendix~\ref{app:moving}).

\subsection{Comparison under camera translation}

Taira et al.\ found the method of Cruz-Mota et al.\ strong under rotation and weaker once the camera moves.
A rotation only changes where the image content lies on the sphere.
A camera translation also causes parallax and changes of perspective, which our modifications do not address.
The overall matching scores of all methods therefore decrease as the camera moves further.
Near the poles, our method still achieves the highest score, although its advantage shrinks with the distance (Table~\ref{tab:move}).
Near the equator, our method and ordinary SIFT perform about equally.
The method of Cruz-Mota et al.\ scores lower there after a translation, in line with the finding of Taira et al.
The cause of this difference remains an open question.
Appendix~\ref{app:moving} shows all latitudes and two more methods.

\begin{table}[t]
\centering
\caption{Matching score (\%) under camera rotation and translation.
The camera is rotated at random and translated by 1/10 or 3/10 of the width of the simulated room (Section~\ref{sec:setup}).
Panoramas and latitude bands as in Fig.~\ref{fig:main}.}
\label{tab:move}
\begin{tabular*}{\columnwidth}{@{\extracolsep{\fill}}lccc@{}}
\toprule
Camera translation (room widths) & none & 1/10 & 3/10\\
\midrule
\multicolumn{4}{@{}l}{\emph{Within $15^\circ$ of a pole}}\\
Ordinary SIFT & 0 & 0 & 0\\
Cruz-Mota et al. & 20 & 13 & 5\\
Ours & \textbf{75} & \textbf{62} & \textbf{44}\\
\midrule
\multicolumn{4}{@{}l}{\emph{Within $15^\circ$ of the equator}}\\
Ordinary SIFT & 75 & 48 & 33\\
Cruz-Mota et al. & 71 & 35 & 16\\
Ours & 78 & 48 & 33\\
\bottomrule
\end{tabular*}
\end{table}

\subsection{Practical recommendations}

For practitioners, we recommend spherical SIFT with the three modifications if the camera tilts or if floors and ceilings matter.
If the camera stays upright and the scene lies near the equator, ordinary SIFT may be sufficient.
For datasets with large camera translations, we find that using several scales instead of one increases the number of correct matches (Appendix~\ref{app:choices}).

\section{Conclusion}

In this paper, we identified three steps that make the spherical SIFT by Cruz-Mota et al.\ lose matches near the poles: where the image is sampled, against which directions gradients are measured, and how the orientation of a keypoint is chosen.
We demonstrated that each of our proposed modifications contributes to recovering these matches, and that with all three, keypoints near the poles are matched almost as reliably as near the equator when the camera rotates.
A promising direction for future work is to apply the same geometric principle to other local feature descriptors, to realize their full potential on panoramic images in practice.

\section*{Acknowledgements}

The author used AI tools (Claude Code and Codex) to write code, run experiments, and draft and revise the text, and takes full responsibility for the content.

\clearpage
\appendix
\section{Rotation invariance}\label{app:geometry}

\subsection{Pixels, rays and gradients}\label{app:rays}

The camera axes point right, down and forward.
Each equatorial pixel of a $2H\times H$ equirectangular panorama spans $\delta=\pi/H$ radians.
Pixel centres are indexed from $(0,0)$ at the top left.
Longitude $\lambda$ increases rightwards and latitude $\varphi$ downwards.
For pixel $(x,y)$,
\[
 \lambda=(x+\tfrac12)\delta-\pi,\qquad
 \varphi=(y+\tfrac12)\delta-\pi/2.
\]
The unit ray is
\[
 p=(\cos\varphi\sin\lambda,\sin\varphi,\cos\varphi\cos\lambda).
\]
The longitude is recovered as $\operatorname{atan2}(p_x,p_z)$ and the latitude as $\operatorname{atan2}(p_y,\sqrt{p_x^2+p_z^2})$.

Differentiation gives $\partial_\lambda p=\cos\varphi\,e$ and $\partial_\varphi p=s$ with
\[
\begin{aligned}
 e&=(\cos\lambda,0,-\sin\lambda),\\
 s&=(-\sin\varphi\sin\lambda,\cos\varphi,-\sin\varphi\cos\lambda).
\end{aligned}
\]
East $e$ and south $s=p\times e$ are perpendicular unit tangents.
The tangent gradient $g=\nabla L$ of the blurred image $L$ satisfies $g\cdot v=dL(v)$, the directional derivative along any tangent $v$.
Taking the ray derivatives as $v$ gives, with subscripts denoting angular derivatives,
\[
 g=\frac{L_\lambda}{\cos\varphi}\,e+L_\varphi\,s.
\]
At a pole the longitude is undefined, but derivatives can be taken along great circles in any two orthogonal tangent directions.
No pixel centre lies exactly at a pole.

\subsection{Sample positions}\label{app:paths}

Let $t u$ be an offset at the keypoint $p$, with a unit tangent $u$ and $0\le t<\pi$.
The corresponding great circle, parametrized by arc length $r$, is
\[
 q(r)=p\cos r+u\sin r.
\]
Orthonormality gives $q(0)=p$, $q'(0)=u$, unit speed and normal acceleration $q''=-q$.
Since $p\cdot q=\cos r$, the angle from $p$ is $r$ for $0\le r\le\pi$.

The exponential map yields the sample $q(t)$.
A perspective image instead places the sample in the plane that touches the sphere at $p$.
Normalizing the ray $p+t u$ divides both coefficients by $\sqrt{1+t^2}$, giving $q(\arctan t)$.
The angular separation increases from zero, since
\[
 0\le t-\arctan t=\int_0^t\frac{z^2}{1+z^2}\,dz
 \le\int_0^t z^2\,dz=t^3/3.
\]

\subsection{Parallel transport}\label{app:transport}

For $0<r<\pi$, transporting a gradient from $q=q(r)$ to $p$ preserves components along and across the shorter arc.
At $q$ use the forward and transverse unit vectors
\[
 a=q'(r)=-p\sin r+u\cos r,\qquad w=p\times u.
\]
A tangent vector is parallel along an arc if its derivative has no tangent component.
This holds for both of these orthonormal tangents, because their derivatives are $a'=-q$ and $w'=0$.
Thus parallel transport $T=\mathcal{T}_{q\to p}$ sends $a$ to $u$ and fixes $w$.

For any tangent $g$ at $q\ne-p$, the transport is
\[
 Tg=g-\frac{g\cdot p}{1+p\cdot q}(p+q).
\]
It suffices to verify this on the basis $(a,w)$.
The right side fixes $w$.
For $g=a$, we substitute $a\cdot p=-\sin r$ and $p+q=(1+\cos r)p+u\sin r$.
The $p$ components cancel and the coefficient of $u$ is
$\cos r+\sin^2 r/(1+\cos r)=1$.
Linearity gives the result for all $g$.
At $q=p$ the formula is the identity.
At $q=-p$ the denominator vanishes and the shortest arc is not unique.
The exponential map and parallel transport serve the same purpose in convolutional networks on curved surfaces~\cite{cohen2019}.

\subsection{Camera rotation}\label{app:rotation}

For a proper rotation $R$, let the blurred image $L$ and its rotated version $L'$ satisfy $L'(Rq)=L(q)$ everywhere.
For their gradients $g,g'$, differentiation along any tangent $v$ at $q$ gives
\[
 g'(Rq)\cdot Rv=g(q)\cdot v=Rg(q)\cdot Rv.
\]
Since $Rv$ ranges over the new tangent plane and both $g'(Rq)$ and $Rg(q)$ lie in it, $g'(Rq)=Rg(q)$.
By linearity, rotating $p,u$ rotates either sample by $R$.
The transport formula also commutes with $R$ because it uses only vector sums, scalings and dot products.

Suppose finitely many samples $q_k\ne-p$ used for orientation rotate with $p$.
Let $T_k$ transport from $q_k$ to $p$ and $r_k$ be the angle between the rays.
For any weight $\omega$ of this angle, the vector sum
\[
 m=\sum_k\omega(r_k)T_k g(q_k)
\]
becomes $Rm$, since all $r_k$ stay fixed.
If $m\ne0$, the keypoint frame has axes $b=m/\|m\|$ and $p\times b$.
Both rotate by $R$ because proper rotations preserve cross products.

For a keypoint of unchanged scale, the descriptor grid is laid out in these axes.
Each offset $t u$ becomes $R(t u)$, including any zero offset.
Samples and transported gradients therefore rotate together.
Dot products with the rotated axes leave offset and gradient coordinates unchanged.

The proof assumes $m\ne0$; if the gradients nearly cancel, the orientation is unstable.
It also does not cover image sampling, errors of the detector, or an orientation grid aligned with east and south, which does not rotate with the image.

\subsection{Orthogonal projection of gradients}\label{app:projection}

\begin{figure}[!t]
\centering
\includegraphics[width=\columnwidth]{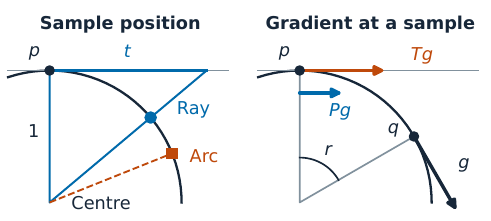}
\caption{Left, at tangent offset $t$ the pinhole ray meets the unit sphere before the endpoint of the arc of length $t$.
Right, $P$ projects onto the tangent plane at keypoint $p$.
For the gradient $g$ along the arc at sample $q$, $r=60^\circ$ from $p$, transport $Tg$ preserves length and $Pg$ (drawn lower) halves it.}
\label{fig:geometry}
\end{figure}

We compare transport and projection at $q$ for $r<\pi/2$ and $c=\cos r>0$ (Fig.~\ref{fig:geometry}).
Orthogonal projection $Pg=g-(g\cdot p)p$ sends $a$ to $cu$ and fixes $w$.
For $g=Aa+Bw\ne0$ the length ratio $\|Pg\|/\|g\|$ therefore lies between $c$ and 1.
The dot product of $Tg$ and $Pg$ is $cA^2+B^2>0$.
Dividing the absolute determinant in the $(u,w)$ basis by this dot product gives, for their angle $\gamma$,
\[
 \tan\gamma=\frac{(1-c)|AB|}{cA^2+B^2}
 \le\frac{1-c}{2\sqrt c}.
\]
This follows from $(\sqrt c\,|A|-|B|)^2\ge0$, with equality for $|B|=\sqrt c\,|A|$.
The maximum angle increases with $r$ because $1/\sqrt c-\sqrt c$ increases as $c$ falls.
For gradients along or across the arc, $Tg$ and $Pg$ agree in direction.
At $r=\pi/2$ a gradient along the arc projects to zero.

Next, we differentiate the continuous perspective image $G(p+t u)=L(q)$, with $r=\arctan t$.
Differentiating $z/\|z\|$ at $z=p+t u$ along an image-plane vector $h$ gives $(h-q(q\cdot h))/\|z\|$.
Here $1/\|z\|=c$ and $u-q\sin r=ca$, so the derivative sends $u$ to $c^2a$ and $w$ to $cw$.
The chain rule gives $\nabla G=c^2Au+cBw=cPg$.
The gradient of the perspective image is therefore the projected gradient, up to the factor $c$.

\subsection{Numerical difference between the two patches}\label{app:bounds}

For scale $\sigma=2$ equatorial pixels and $H=512$, consider a centred $20\times20$ grid with a spacing of $0.75\sigma\delta$.
Its corner lies $9.5$ steps along each axis, at radius
\[
 t_* =\sqrt{2}\,(7.125)\,2\pi/512\simeq0.12365446.
\]
At equal tangent offsets, the angular separation between ray and arc samples is at most $t_*^3/3<0.03612^\circ$ after conversion to degrees.
Their corner separation $(t_*-\arctan t_*)/\delta$ is about $0.10$ equatorial pixels.
Both patches have $r\le t_*$.
With $c=\cos t_*$, the projected and the transported gradient at the same sample differ in direction by at most $\arctan((1-c)/(2\sqrt c))\simeq0.21958^\circ$.

To compare the two patches in practice, we use the same 800 single-scale keypoints per image, the same gradients on the sphere and, for each patch, its own orientation from the sum of the projected or transported gradients.
Over 24 roll pairs on eight development scenes (Appendix~\ref{app:tests}, earlier version of the test), the perspective patch with projection matches 18,111 of 19,200 keypoints and the exponential map with transport matches 18,113.
Of the 728 keypoints that land within $15^\circ$ of a pole, each matches 699, though not necessarily the same ones.

\section{Full description of the method}\label{app:recipe}

Our reference implementation contains two versions of the method.
The \emph{single-scale version} finds keypoints of one size.
It supplies the keypoints of Table~\ref{tab:steps} and their modified orientations. The other two modifications are made inside the program of Cruz-Mota et al., which keeps its own descriptor histogram and its rounding to pixels.
The \emph{multi-scale version} of Fig.~\ref{fig:main} searches the same scales as ordinary SIFT.
We describe the single-scale version first.

\paragraph{Blur.}
The input is an 8-bit grey panorama.
Let $B_\tau$ be the panorama after a Gaussian blur on the sphere, the solution of the heat equation, with a scale of $\tau$ equatorial pixels.
We compute it by expanding the panorama in spherical harmonics, the counterpart of Fourier series on the sphere, up to degree $H-1$, multiplying each coefficient of degree $\ell$ by $\exp[-\ell(\ell+1)(\tau\delta)^2/2]$ and reconstructing the image on the same grid.
Neighbouring pixels are found across the left and right edges by wrapping the columns, and across a pole by reflecting the rows and shifting the columns by half the image width.

\paragraph{Keypoints.}
For $\sigma=2$ and $k=2^{1/3}$, the response is
\[
 D_\sigma=(B_{\sigma\sqrt k}-B_{\sigma/\sqrt k})/\log k.
\]
The candidates are maxima above 1 and minima below $-1$ among $3\times3$ pixels.
Three Newton steps refine the position of each candidate.
In each step, we read $D_\sigma$ by cubic spline interpolation at a $3\times3$ exponential-map grid aligned east and south with spacing $0.7$ equatorial pixels.
Centred differences give the gradient and the Hessian $\mathcal{H}$, and the exponential map is applied to the Newton step.
If $\mathcal{H}$ is singular, the candidate stays where it is.

With the values before the third step, we require $\det\mathcal{H}>(\operatorname{tr}\mathcal{H})^2/12.1$ to reject edges and $\mathcal{H}_{11}D_\sigma<0$ to check the curvature.
The last step must be shorter than $0.25$ equatorial pixels, and the keypoint must lie within a chord of $3\delta$ of its candidate.
Keypoints are ranked by their absolute response before the third step.
Of two keypoints within a chord of $0.5\delta$, the weaker is dropped, and at most 800 keypoints are kept.

\paragraph{Gradients.}
Gradients are computed from $L=B_{1.44}$, a blur of $0.72\sigma$.
At each pixel, centred differences estimate the derivatives $L_\lambda$ and $L_\varphi$, which give $g$ (Appendix~\ref{app:rays}).
The constant factor $1/\delta$ is omitted because the normalization cancels it.
The three components of $g$ are interpolated bilinearly at $q$, the component along $q$ is removed, and the result is transported to $p$.

\paragraph{Orientation.}
The samples form a $19\times19$ exponential-map grid with east and south offsets from $-4.5\sigma\delta$ to $4.5\sigma\delta$ in steps of $0.5\sigma\delta$.
The transported gradients are weighted by a centred Gaussian with an angular standard deviation of $1.5\sigma\delta$ and summed.
The unit vector along the sum is the first axis $b$ of Appendix~\ref{app:rotation}.
If the sum is zero, $b$ is the first axis of this grid.

\paragraph{Descriptor.}
The samples lie at the offsets $\sigma\delta(X,Y)$ in the axes $b$ and $p\times b$, with $X$ and $Y$ from $0.75\{-9.5,-8.5,\ldots,9.5\}$.
Let $\beta$ be the angle of the transported gradient in radians, from the first axis towards the second.
The gradient magnitude is weighted by $\exp[-(X^2+Y^2)/(2\cdot6^2)]$ and added to a histogram with $4\times4$ cells and eight directions at fractional column, row and bin indices
\[
 (1.5+X/3,\ 1.5+Y/3,\ 4\beta/\pi).
\]
Each vote is split linearly between the neighbouring integers on all three axes.
Votes outside the $4\times4$ cells are discarded, and directions wrap modulo 8.
Finally, each entry is clipped at $0.2$ times the Euclidean norm of the vector, divided by the sum of the clipped entries and replaced by its square root, which gives RootSIFT~\cite{lowe2004,arandjelovic2012}.
A histogram without votes stays zero.

\paragraph{Five sizes.}
The single-scale version can also repeat its search at five sizes, $\sigma=1.6k^j$ for $j=1,\ldots,5$, each with a gradient blur of $\sigma/\sqrt2$.
From the strongest to the weakest, it drops each keypoint that lies within $\max(1,\min(\sigma_1,\sigma_2)/2)$ equatorial pixels of a kept one of another size, where $\sigma_1$ and $\sigma_2$ are the two sizes.
It keeps at most 800 in total.

\paragraph{Multi-scale version.}
The blur levels follow standard SIFT: three intervals per octave, four octaves, the first on a doubled panorama, with an assumed blur of 0.5 pixels in the input.
All blurs act on the sphere as above.
Let $L(p,\sigma)$ be the panorama blurred to the scale $\sigma$ at direction $p$.
As in SIFT, we take the difference
\[
 D(p,\sigma)=L(p,2^{1/3}\sigma)-L(p,\sigma).
\]
Keypoints are the positive local maxima and the negative local minima of $D$ over $p$ and $\sigma$ together~\cite{lindeberg1998,lowe2004}.
This definition does not depend on the pixel grid or on the position of the poles.
We interpolate $D$ by cubic splines in position and in $\log\sigma$.
We start from samples that are extrema among 26 neighbours, on an exponential-map grid of one pixel spacing and over three blur levels, and at which $|D|$ reaches 80\% of the contrast threshold given below.
From each of them we climb to the extremum by Newton's method over position, in east and south coordinates, and scale together.
The curvatures are made negative for a maximum and positive for a minimum, and a step is at most 0.5 long, with positions in units of $\sigma$ and scales in blur levels; if $D$ does not improve, we try again with half the step.
The search ends when the full Newton step is shorter than $10^{-6}$ in these units, and the few searches that do not end within 60 steps are dropped.
We keep the end points at which all three curvatures have the right sign, the contrast exceeds $0.02/3$ of the grey range and the two spatial curvatures differ by a factor of less than 10.
Searches that end at the same extremum give one keypoint.
Gradients come from the blur level nearest to the scale of the keypoint.
The orientation uses the same weights on a grid with steps of $0.5\sigma\delta$ inside a circle of radius $4.5\sigma\delta$.
The descriptor uses $30\times30$ samples in steps of $0.5\sigma\delta$, with the same cells and weights.
The methods that work on images in the plane use the same search and the same orientation from the sum, computed in the plane.

\paragraph{Earlier version of the search.}
Figure~\ref{fig:guide}, the upper two blocks of Table~\ref{tab:choices}, the counts at the end of Appendix~\ref{app:steps} and the first numbers in Table~\ref{tab:search} were obtained with an earlier search.
In it, a keypoint is an extremum among its 26 neighbours, or its 8 neighbours at a single scale, placed by a quadratic fit as in SIFT, which is repeated up to four times if the centre shifts.
On the sphere, and for all methods in Table~\ref{tab:search}, only the stronger of two keypoints of one level within half an equatorial pixel of that level is kept.
Where our own code uses a histogram for the orientation, it chooses up to two peaks of a smoothed histogram of 36 directions, each above 80\% of the highest.

\section{Experimental details}\label{app:tests}

Table~\ref{tab:setups} lists the differences between the two types of comparison in Sec.~\ref{sec:experiments}.
``Near a pole'' refers to the position in the second image in Table~\ref{tab:steps}, and to the position closer to a pole in Fig.~\ref{fig:main} and Table~\ref{tab:move}.

\begin{table}[t]
\centering
\caption{Differences between the two types of comparison.}
\label{tab:setups}
\small
\begin{tabular}{@{}>{\raggedright\arraybackslash}p{0.19\columnwidth}>{\raggedright\arraybackslash}p{0.35\columnwidth}>{\raggedright\arraybackslash}p{0.36\columnwidth}@{}}
\toprule
& Table~\ref{tab:steps} (ablation) & Fig.~\ref{fig:main} and Table~\ref{tab:move}\\
\midrule
Panoramas & 20, including the ones we used to develop the method & 15 new ones, with results examined only after the method was fixed\\
Rotations & Rolls of $30^\circ$, $60^\circ$ and $90^\circ$ & Six random rotations per panorama; in Table~\ref{tab:move} also three with each translation\\
Keypoints & The same for all versions, at one scale & Each method finds its own, at all scales\\
Our score near a pole & 96\% & 75\% (rotation only)\\
\bottomrule
\end{tabular}
\end{table}

\begin{figure*}[t]
\centering
\includegraphics[width=\textwidth]{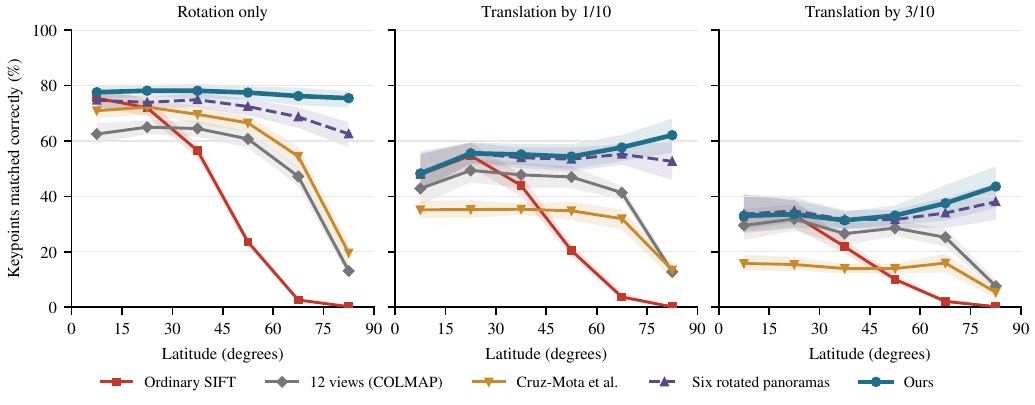}
\caption{Keypoints matched correctly at each latitude, for five methods.
The camera is rotated at random and translated by 0, 1/10 or 3/10 of the width of the simulated room.
Panoramas, settings, latitudes and intervals as in Fig.~\ref{fig:main}, with three rotations for each translation.}
\label{fig:moving}
\end{figure*}

\paragraph{Panoramas.}
The 35 panoramas are public and come from Poly Haven.
Eight scenes served to develop the method: Kiara 1 Dawn, Modern Buildings 2, Photo Studio 01, Potsdamer Platz, Rosendal Park Sunset, Shanghai Bund, Studio Small 08 and Venice Sunset.
Twelve further scenes: Aarfontein Pan, Abandoned Bakery, Abandoned Church, Abandoned Factory Canteen 01, Abandoned Greenhouse, Abandoned Hopper Terminal 01, Abandoned Parking, Abandoned Pathway, Abandoned Slipway, Abandoned Tank Farm 01, Adams Place Bridge and Aerodynamics Workshop.
Table~\ref{tab:steps} uses all 20.
Figure~\ref{fig:guide} and Table~\ref{tab:choices} use the twelve.
Earlier versions of our method were also tested on these twelve.
Figures~\ref{fig:main} and~\ref{fig:moving} and Tables~\ref{tab:move} and~\ref{tab:search} use 15 other panoramas, drawn at random from the same source: Abandoned Construction, Aviation Museum Hill, Cloud Layers, Ehingen Hillside 02, Ingwe Beach Dawn, Kiara 4 Mid-Morning, Little Paris Under Tower, Mossy Forest, Old Tree in City Park, Park Parking, Quadrangle Cloudy, Straw Rolls Field 01, White Home Studio, White Studio 05 and Zavelstein.
Their results were examined only after the method was fixed.

\paragraph{Ground truth.}
For the two comparisons in the main text, every grey image of $1024\times512$ pixels is rendered directly from an original of $4096\times2048$ pixels, averaging 16 samples per pixel, after rotating the scene by a random angle about the vertical axis, the same for both images of a pair.
Neither image is resampled from the other.
For a roll we rotate the camera about its forward axis.
For a translation we follow Taira et al.~\cite{taira2015} and project the panorama onto the inside of a cube, as seen from its centre.
The width of this room is the length of a side.
The camera starts at 1/10 of the room width from the rear wall and moves forward by 1/10 or 3/10 of it.
For translations in the twelve scenes of Fig.~\ref{fig:guide} and Table~\ref{tab:choices} it also rotates by $30^\circ$ about the vertical axis and rolls by $30^\circ$ or $90^\circ$.
For the 15 scenes the second camera is rotated by a random angle about the vertical axis and tilted by $15^\circ$ to $90^\circ$ about a random horizontal axis: six rotations without a translation and three with each translation.
No object in the room can occlude a point.
The count for COLMAP's SIFT in the introduction (16 of 5,715 keypoints, counting each orientation) and Fig.~\ref{fig:cost} both come from an earlier version of this test, in which the rolled image was rendered from the upright one of $1024\times512$ pixels.

\paragraph{Matching.}
We compare RootSIFT descriptors~\cite{arandjelovic2012}.
A keypoint can have several orientations and so several descriptors.
The distance of two keypoints is the Euclidean distance of their closest descriptors.
They match if each is the nearest neighbour of the other and their distance is less than 0.8 times that to the second nearest keypoint, in both directions.
Each keypoint is counted once, except in the COLMAP count of the introduction.
For Tables~\ref{tab:steps} and~\ref{tab:all} single descriptors are compared instead, where the second nearest is the nearest descriptor that belongs to another keypoint than the best match.
The closest pairs are then kept such that no keypoint is used twice.
All intervals are 95\% confidence intervals from 10,000 bootstrap samples of the scenes.

\paragraph{Methods compared.}
In Figs.~\ref{fig:main} and~\ref{fig:moving}, ordinary SIFT, the 12 views, the six rotated panoramas and ours use one implementation with the same scales (three per octave, starting on a doubled image), thresholds, patch and limit of 800 descriptors.
They also share the search and the orientation from the sum.
They differ only in the surface on which they work, and in the resampling, the treatment of the image border and the choice between overlapping views that this requires.
The 12 views are those of COLMAP's example for panoramas~\cite{colmaprigs}: $90^\circ$ wide, in three rows of four, with a gap of about $10^\circ$ around each pole.
For the six rotated panoramas we rotate the panorama about the forward axis in steps of $30^\circ$ and keep each keypoint only in the copy whose middle row is nearest, at most $15^\circ$ away.

\paragraph{The method of Cruz-Mota et al.}
We run the authors' published program, SIFTS 1.1~\cite{cruzmota2009}, in Octave, with a different library for the blur on the sphere.
As described in Sec.~\ref{sec:setup}, we double the image size and lower the contrast threshold to a quarter in Figs.~\ref{fig:main} and~\ref{fig:moving}.
The program uses its own search, and a keypoint can have several orientations.
In Figs.~\ref{fig:main} and~\ref{fig:moving}, we keep its strongest keypoints, as many as fit into 800 descriptors per image.
In higher octaves, $\delta$ in \eqref{eq:cmsamples} is the pixel spacing of the reduced image.
The program differs from the paper in two relevant points.
It divides the longitude derivative by $\cos\varphi$, as in \eqref{eq:gradient}, whereas the printed equations omit this factor.
The paper describes an orientation window centred on the keypoint, whereas in the program the pixels of the window are shifted up by about half a row, and its Gaussian weight is centred one row below and one column to the right of the keypoint.
The authors also describe a second descriptor, ordinary SIFT on a stereographic image around the keypoint, which we did not test.

\section{Full results of the ablation study}\label{app:steps}

Table~\ref{tab:all} lists all eight combinations, of which Table~\ref{tab:steps} shows four.
Every version describes the same 800 keypoints per image, found by our detector at one scale ($\sigma=2$ pixels).
The gain of a modification depends on those made before it.
Averaged over the six orders in which three modifications can be made, the samples gain 34 percentage points near a pole and 1 elsewhere, the directions 16 and 0, and the orientation 9 and 6.
With the original orientation step, a keypoint can have several orientations; with the modified step, it has one.

\begin{table}[t]
\centering
\caption{Keypoints matched correctly (\%) after a roll, on the same keypoints.
A dot marks a modification.}
\label{tab:all}
\setlength{\tabcolsep}{3pt}
\begin{tabular*}{\columnwidth}{@{\extracolsep{\fill}}ccccc@{}}
\toprule
Samples & Directions & Orientation & Near a pole & Elsewhere\\
\midrule
 &  &  & 36.5 & 87.2\\
$\bullet$ &  &  & 65.1 & 88.1\\
 & $\bullet$ &  & 46.6 & 87.5\\
 &  & $\bullet$ & 44.6 & 93.0\\
$\bullet$ & $\bullet$ &  & 84.3 & 88.6\\
$\bullet$ &  & $\bullet$ & 73.1 & 93.8\\
 & $\bullet$ & $\bullet$ & 54.3 & 93.2\\
$\bullet$ & $\bullet$ & $\bullet$ & 95.5 & 94.4\\
\bottomrule
\end{tabular*}
\end{table}

The gain from the samples includes every difference between the two grids: not only their shape, but also their size, density and weights.

\paragraph{Details of the orientation step.}\label{app:orientation}
We start from the program of Cruz-Mota et al.\ with the first two modifications and replace details of its orientation step.
Centring the window alone gains 5.6 percentage points near a pole and 4.6 elsewhere, compared with 11.3 and 5.8 for the whole modification.
In an earlier run of the same test on the eight development scenes we also tried a wider window, a smoothed histogram, reading between pixels and common axes for the gradients in this window.
Centring contributed most.
With all five changes and on all 20 scenes, the histogram scored within half a percentage point of the sum.

In an earlier test on 12 scenes, where the method detected its own keypoints at all scales, the histogram matched 74\% of its keypoints and the sum 71\%.
A second orientation gives a keypoint a second descriptor to match.
This second descriptor, however, can take the place of another keypoint: with at most 800 descriptors per image, the histogram gave 478 correct matches per pair and the sum 558.

\section{Number of views per panorama}\label{app:guide}

\begin{figure}[t]
\centering
\includegraphics[width=\columnwidth]{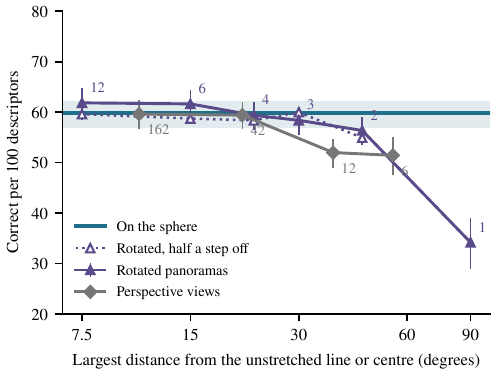}
\caption{Correct matches per 100 descriptors allowed after a roll, on 12 panoramas.
The labels give the number of copies or views.
The horizontal axis is the largest possible distance of a keypoint from the middle row of its copy or the centre of its view.
For the dotted line the copies of the second image are rotated by an extra half step, relative to those of the first.
Bars and the band are 95\% confidence intervals.}
\label{fig:guide}
\end{figure}

If an implementation of spherical SIFT is not available, ordinary SIFT can be applied to rotated copies of the panorama or to perspective views.
A rotated copy has little distortion near its middle row, and a perspective view near its centre.
The more copies or views are used, the less distortion remains in the part that each of them contributes.
Figure~\ref{fig:guide} shows how the number of matches after a roll depends on their number.
For a fair comparison, all methods in this figure use the scales of standard SIFT and the orientation histogram.

We recommend three rotated copies, $60^\circ$ apart, or 42 small views, so that no keypoint lies more than $30^\circ$ from a middle row or $21^\circ$ from a centre.
Both come within two matches per 100 descriptors of the sphere, also after the translations in the same 12 scenes.
After a roll, two copies lose, relative to the sphere, three to five matches, six cube faces or 12 views without gaps about eight, and COLMAP's 12 views about ten.
Six or twelve copies gain about three matches over three copies, but not if the copies of the second image are rotated by an extra half step.
The 42 centres are the corners of an icosahedron and the midpoints of its edges, projected onto the sphere.

\section{Choices independent of the sphere}\label{app:choices}

Some settings affect the methods on the sphere and in the plane alike.
They are independent of our modifications but have a large effect on the number of matches (Table~\ref{tab:choices}).

\begin{table}[t]
\centering
\caption{Correct matches per 100 descriptors allowed.
Without a translation the camera only rolls, and with one it also rotates about the vertical axis.
The upper two blocks share one implementation, and the last block is the single-scale version of our reference implementation.}
\label{tab:choices}
\setlength{\tabcolsep}{3pt}
\begin{tabular*}{\columnwidth}{@{\extracolsep{\fill}}lccc@{}}
\toprule
Translation (widths) & none & 1/10 & 3/10\\
\midrule
\multicolumn{4}{@{}l}{\emph{Scales of standard SIFT}}\\
Ordinary SIFT & 34 & 25 & 16\\
COLMAP's 12 views & 50 & 37 & 25\\
Sphere, histogram & 60 & 41 & 27\\
Sphere, sum (ours) & 70 & 46 & 30\\
\midrule
\multicolumn{4}{@{}l}{\emph{One scale ($\sigma=1.6$ pixels)}}\\
Ordinary SIFT & 46 & 28 & 10\\
COLMAP's 12 views & 58 & 37 & 17\\
Sphere, histogram & 78 & 51 & 19\\
Sphere, sum (ours) & 92 & 55 & 20\\
\midrule
\multicolumn{4}{@{}l}{\emph{Reference implementation, single-scale version}}\\
One scale & 95 & 57 & 20\\
Five scales & 94 & 54 & 29\\
\bottomrule
\end{tabular*}
\end{table}

Keypoints of one scale increase the number of matches of every method after a roll and decrease it after a long translation, because objects then change their size in the image.
One orientation per keypoint leaves room for more keypoints.
On the sphere, the sum gives more correct matches than the histogram in every column.
For long translations, we recommend several scales.

\section{Comparison of all methods and keypoint searches}\label{app:moving}

Figure~\ref{fig:moving} adds two methods that work in the plane to Fig.~\ref{fig:main} and Table~\ref{tab:move}.
The score of COLMAP's 12 views decreases towards the poles, where the views leave gaps.
The score of six rotated panoramas is close to ours except near the poles, where it is 63\% against 75\% if the camera only rotates.
This difference comes from resampling the panorama: six copies rendered directly from the original of higher resolution reach 76\%.
With the same limit of descriptors, the six rotated panoramas give fewer correct matches than ours if the camera only rotates, and about as many if it is also translated, where the confidence interval of the difference includes zero.

\begin{table}[t]
\centering
\caption{Correct matches per 100 descriptors allowed, with the earlier search $\to$ with the new one.
The same 15 panoramas as in Fig.~\ref{fig:main}, one orientation per keypoint.}
\label{tab:search}
\setlength{\tabcolsep}{3pt}
\begin{tabular*}{\columnwidth}{@{\extracolsep{\fill}}lccc@{}}
\toprule
Translation (widths) & none & 1/10 & 3/10\\
\midrule
Ordinary SIFT & 30 $\to$ 31 & 24 $\to$ 25 & 13 $\to$ 14\\
12 perspective views & 51 $\to$ 53 & 38 $\to$ 41 & 23 $\to$ 25\\
Six rotated panoramas & 62 $\to$ 65 & 46 $\to$ 48 & 29 $\to$ 30\\
Ours & 64 $\to$ 68 & 45 $\to$ 49 & 27 $\to$ 30\\
\bottomrule
\end{tabular*}
\end{table}

The new search increases the number of correct matches of every method, and that of ours most (Table~\ref{tab:search}).
Near a pole, the pixels of the panorama lie close together, and the earlier search often detected two nearly coincident keypoints at neighbouring scales.
The two descriptors are similar, so the ratio test can reject both.
Removing near duplicates from the earlier search already gains 1.8 of the 4.2 matches per 100 descriptors that the new search gains after a rotation.
The new search is not one of the three modifications, because it changes how keypoints are detected and not how they are described, and ordinary SIFT benefits from it as well.

\section{3D reconstruction and speed}\label{app:reconstruction}

Both reconstruction experiments predate the new search, and the numbers below are for our single-scale version.

\paragraph{Simulated rooms.}
We placed 12 cameras with up to $22^\circ$ of roll in each of two simulated rooms and reconstructed them with COLMAP.
Every method registered all images.
The root mean square error of the camera positions after alignment, in \% of the room width, was 0.012 and 0.013 with our method, 0.026 in both rooms with ordinary SIFT, and 0.049 and 0.053 with six rotated panoramas.
These are single runs.

\paragraph{Street panoramas.}
On 109 public street panoramas in seven sections, we compared our method, ordinary SIFT and two rotated panoramas, each with its own default settings.
In the largest reconstruction of each section, COLMAP registered 53 images in total with our method, 60 with ordinary SIFT and 70 with two rotated panoramas.
Most of the difference came from one section, where COLMAP found no pair of images to start from with our keypoints.
The cameras are mounted on cars, where we expect little tilt and therefore little gain.
The two experiments are too small to show whether our method improves reconstruction.

\paragraph{Speed.}
With one scale and at most 800 keypoints, our reference implementation processes 132 panoramas of $1024\times512$ pixels per second on an RTX 5090 graphics card limited to 400\,W, one panorama at a time.

\end{document}